\documentclass{article}

\usepackage[preprint]{cpal_2027}

\usepackage{url}
\usepackage{graphicx}
\usepackage{amsmath,amssymb}
\usepackage{booktabs}
\usepackage{subcaption}
\usepackage{hyperref}
\hypersetup{hidelinks,pdfauthor={Yuhan Jiang, Matthew Otten, Qunying Huang, Zichao Wendy Di}}

\graphicspath{{figures/}}

\title{Q-Spec-Phase: Multimodal Spectral Reconstruction with Phase Encoding and Shared Low-rank Quadratic Readout}

\author{%
  \begin{tabular}{@{}c@{}}
    \textbf{Yuhan Jiang}\textsuperscript{1}\qquad
    \textbf{Matthew Otten}\textsuperscript{1}\qquad
    \textbf{Qunying Huang}\textsuperscript{1}\qquad
    \textbf{Zichao Wendy Di}\textsuperscript{2}\\[0.4ex]
    \textsuperscript{1}University of Wisconsin--Madison\\
    \textsuperscript{2}Argonne National Laboratory
  \end{tabular}%
}

\begin{document}

\maketitle

% 250-word abstract
\begin{abstract}
High-dimensional spectra are often generated by a small number of underlying sources, suggesting that reconstruction should exploit structure shared across spectral channels. We introduce Q-Spec-Phase, a compact architecture for reconstructing spectra from partial or complementary observations. The model learns how the observations activate a small set of shared spectral components. It uses learned phase interactions to form the latent representation and a shared low-rank quadratic readout to produce non-negative source activations. We evaluate Q-Spec-Phase on simulated X-ray fluorescence reconstruction from transmission and partial fluorescence measurements. Component ablations show that both the nonlinear phase representation and the structured quadratic readout improve reconstruction at comparable model sizes. Q-Spec-Phase most accurately preserves spectral shape at every tested training size from 60 to 700 samples, while its learned spectral components consistently align with the ten elemental sources in the withheld energy range. At full training size, Q-Spec-Phase achieves X-ray reconstruction accuracy comparable to that of the strongest baseline, using 38\% as many parameters. The same architecture, with 8,710 parameters, also achieves the highest PSNR on two of three RGB-to-hyperspectral benchmarks.
\end{abstract}

\section{Introduction}
\label{sec:intro}

High-dimensional reconstruction targets often have much lower intrinsic complexity than their ambient dimension suggests. A spectrum with hundreds of channels, for example, may arise from a small number of material signatures whose contributions vary across locations. This structure suggests predicting the target through shared source signatures and their activations rather than treating every output channel independently. In multimodal reconstruction, however, those activations must be inferred from partial measurements, lower-dimensional projections, or a physically distinct sensing modality observing the same scene. The challenge is to learn this observation-to-source map efficiently, particularly when paired training data are limited.

Combining complementary sensing modalities can reduce ambiguities in single-modality reconstruction. In X-ray imaging, joint reconstruction from fluorescence and transmission measurements has been shown to improve problem conditioning and elemental recovery by coupling structural and compositional information~\citep{diOptimizationBasedApproach2016,diJointReconstructionXray2017}. A related formulation combining ptychography and fluorescence uses shared physical variables to improve reconstruction stability and accuracy in simulations~\citep{zouJointVariationalMultimodal2026}. These approaches couple modalities through explicit forward models. Here we allow the sensing relationship to be unknown and learn the cross-modal connection from paired observations through a shared latent-source representation.

This perspective connects to several established approaches. Hyperspectral unmixing represents measured spectra as mixtures of endmember signatures and their abundances, often using nonnegative matrix factorization~\citep{fengHyperspectralUnmixingNMF2022} or autoencoders whose decoder weights act as endmembers~\citep{palssonHyperspectralUnmixingUsing2018}; however, these methods typically infer the mixture from the target spectrum itself rather than from partial or physically distinct observations. Spectral-reconstruction networks instead learn a direct observation-to-spectrum map. MST++ models spectral correlations through spectral-wise attention~\citep{caiMSTMultistageSpectralwise2022}, while GMSR uses a state-space architecture designed for efficient spectral reconstruction~\citep{wangGMSRGradientintegratedMamba2026}. Such models do not explicitly constrain the output to arise from a small set of shared non-negative sources. Related ingredients also appear separately in complex-valued neural networks, which use amplitude and phase representations~\citep{trabelsiDeepComplexNetworks2018}, and in low-rank bilinear models, which factorize second-order interactions~\citep{kongLowRankBilinear2017}, and in PSD models, which represent non-negative functions as positive semidefinite quadratic forms of a feature map~\citep{marteau-fereyNonparametricModelsNonnegative2020}. These approaches motivate, but do not combine, the two structures studied here: observation-dependent phase interference and a shared low-rank quadratic source representation.

We investigate whether mathematical structures motivated by quantum theory provide a useful structured prior for this problem. Quantum-inspired machine learning (QiML) uses such structures within otherwise classical computation~\citep{huynhQuantuminspiredMachineLearning2027}. We introduce Q-Spec-Phase, which combines learned phase interference with a shared low-rank positive semidefinite (PSD) quadratic readout. A contextual encoder predicts phases from the observation neighborhood; these phases control interference between complex terms and produce a normalized latent state. Shared quadratic forms then yield non-negative latent activations that are combined with learned source signatures across all output channels. For state dimension \(d\), \(n\) outputs, and \(M\) fixed-rank shared forms, the readout scales as \(O(M(d+n))\), compared with \(O(nd^2)\) for independent quadratic readouts. The computation is entirely classical; the quantum analogy motivates the representation and readout structure rather than a claim of quantum computational advantage. Because fixed quantum-inspired feature maps do not necessarily outperform matched classical representations~\citep{ogunadeMatchedSpectralBenchmark2026}, we test the contribution of the proposed components directly through controlled ablations.

Our primary testbed is simulated X-ray transmission (XRT) and fluorescence (XRF). The model receives complete XRT together with a partial XRF spectrum and reconstructs withheld fluorescence channels. This setting is useful because the XRF target is generated by a known non-negative mixture of elemental spectra, allowing us to test not only predictive accuracy but also whether the learned latent signatures align with the physical sources that generated the data. We additionally evaluate the same architecture on RGB-to-hyperspectral reconstruction, where the input is a distinct sensing modality and no target spectral bands are observed.

We make three contributions. First, we introduce a compact multimodal reconstruction architecture in which learned phase interference maps observations to a normalized latent state and shared low-rank PSD quadratic forms provide non-negative source activations. Second, we evaluate this structured prior through parameter-matched component ablations and a training-size sweep; on the X-ray task, Q-Spec-Phase achieves the lowest spectral angle at every tested training size from 60 to 700 samples. Third, we examine the learned representation itself: across five random seeds, the dominant signatures align with all ten elemental sources represented in the withheld spectral interval. At full training size, Q-Spec-Phase approaches the strongest X-ray comparison method with substantially fewer parameters, and the same architecture with 8,710 parameters achieves the highest PSNR among the compared methods on two of three RGB-to-hyperspectral benchmarks.

\section{Parsimonious Multimodal Reconstruction}
\label{sec:principle}

Let \(\xi\) denote an unobserved scene or physical system and \(P\) the number of co-registered locations. We distinguish an auxiliary observation \(X\) from the reconstruction target \(Y\):
\begin{equation}
  X=\mathcal{A}(\xi)\in\mathbb{R}^{P\times m},
  \qquad
  Y=\mathcal{T}(\xi)\in\mathbb{R}^{P\times n},
  \label{eq:observation_model}
\end{equation}
where \(\mathcal{A}\) and \(\mathcal{T}\) are distinct, possibly noisy sensing processes. They need not be known, linear, invertible, or dimension matched. In the X-ray task, they correspond to X-ray transmission (XRT) and fluorescence (XRF); in RGB-to-hyperspectral reconstruction, they correspond to RGB and hyperspectral sensing.

The predictor may use the auxiliary observation alone or together with a partial observation of the target. We write
\[
Z=X
\quad\text{or}\quad
Z=[X,\mathcal{C}(Y)],
\]
where \(\mathcal{C}\) selects or compresses the available target measurements. For a neighborhood \(\mathcal{N}(p)\) around location \(p\), we model the conditional mean
\begin{equation}
  \mu_p
  \equiv
  \mathbb{E}\!\left[Y_{p,:}\mid Z_{\mathcal{N}(p),:}\right]
  =
  f_\star\!\left(Z_{\mathcal{N}(p),:}\right).
  \label{eq:conditional_mean}
\end{equation}
For X-ray completion, \(Z\) contains XRT together with a compressed representation of the measured XRF channels; for RGB-to-hyperspectral reconstruction, \(Z=X\).

For the non-negative spectral targets considered here, we assume the following shared-source model for the conditional mean,
\begin{equation}
  \mu_{p,c}
  \approx
  \sum_{\ell=1}^{M}w_{c\ell}q_{p,\ell},
  \qquad
  w_{c\ell}\geq0,\quad
  q_{p,\ell}\geq0,\quad
  M\ll n .
  \label{eq:source_model}
\end{equation}
The columns of \(W=[w_{c\ell}]\in\mathbb{R}_+^{n\times M}\) are shared source signatures. The activation \(q_{p,\ell}\) depends on the available observations \(Z_{\mathcal{N}(p),:}\). The mixture assumption leaves this dependence unspecified.

Q-Spec-Phase encodes the observation neighborhood as a unit-norm complex state \(\psi_p\in\mathbb{C}^d\) with real representation \(\psi_{\mathbb{R},p}=[\operatorname{Re}\psi_p;\operatorname{Im}\psi_p]\in\mathbb{R}^{2d}\). It computes each activation as a squared projection of this state,
\begin{equation}
  q_{p,\ell}=\left\lVert U_\ell^\top\psi_{\mathbb{R},p}\right\rVert_2^2,
  \label{eq:parsimonious_readout}
\end{equation}
where \(U_\ell\in\mathbb{R}^{2d\times r}\). Each \(q_{p,\ell}\) is a quadratic form with positive semidefinite (PSD) matrix \(U_\ell U_\ell^\top\) of rank at most \(r\). The quadratic matrix for channel \(c\) is \(\sum_\ell w_{c\ell}U_\ell U_\ell^\top\), so every channel draws on the same \(M\) PSD matrices.

The mixture in Eq.~\eqref{eq:source_model} gives the uncalibrated prediction \(z_{p,c}\). Across locations, \([z_{p,c}]=QW^\top\) with \(Q=[q_{p,\ell}]\). Since \(Q\) and \(W\) are non-negative, this matrix has non-negative rank at most \(M\). Before calibration, the shared readout uses \(M(2dr+n)\) parameters, compared with \(nd(2d+1)\) for a separate dense quadratic form on \(\mathbb{R}^{2d}\) per output channel and \(n(2d+1)\) for an affine readout with one learned offset per channel (see details in Section~\ref{sec:ablations}).

More generally, a dense \(k\times k\) convolutional readout from \(C_{\mathrm{in}}\) feature channels to \(n\) outputs uses \(k^2 C_{\mathrm{in}} n\) weights, plus \(n\) biases when included. The MLP, U-Net, Transformer, and state-space models in the X-ray benchmark use convolutional readouts on their own feature maps. Table~\ref{tab:main} compares total parameter counts and measured inference latency for the complete models.

\section{Q-Spec-Phase Architecture}
\label{sec:model}

\begin{figure}
    \centering
    \includegraphics[width=1\linewidth, trim={0 3cm 0 4cm},clip]{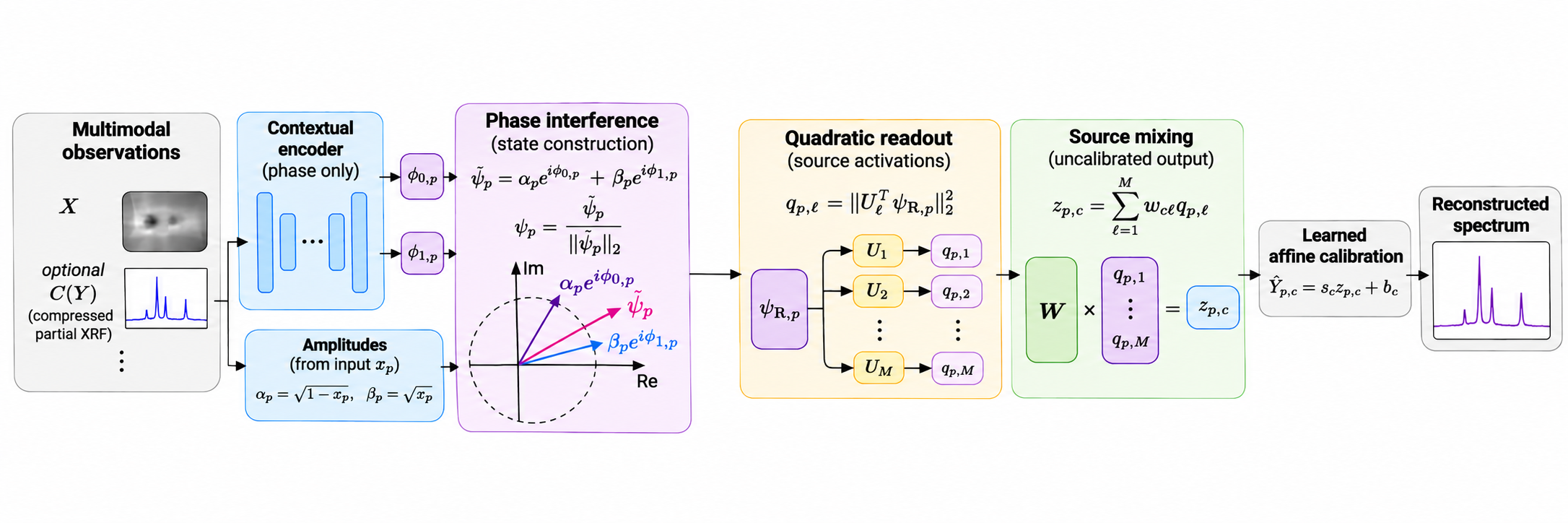}
    \caption{Overview of Q-Spec-Phase architecture}
    \label{fig:architectur}
\end{figure}

Q-Spec-Phase implements the shared-source model of Section~\ref{sec:principle} in two stages. First, a contextual encoder maps the available observations to a normalized complex state whose amplitudes depend on learned phase interference. Second, a shared low-rank quadratic readout maps this state to non-negative latent activations and combines them into the target spectrum (see Fig~\ref{fig:architectur}).

\subsection{Phase-Encoded Latent State}
\label{sec:phase}

Let \(h\) denote a feature-wise map into \([0,1]\). At each location \(p\), the available observations are encoded as
\begin{equation}
  u_p=h(Z_{p,:})\in[0,1]^{d-1},
  \qquad
  x_p=[u_p;\,1]\in[0,1]^d .
  \label{eq:input_encoding}
\end{equation}
Here \(Z\) may contain the auxiliary observation alone or its concatenation with a compressed partial observation of the target. The appended constant provides a reference component against which the data-dependent amplitudes can be represented after normalization.

Rather than mapping \(x\) directly to a latent feature vector, Q-Spec-Phase uses the surrounding observations to predict two phase fields. Two independent \(k\times k\) convolutions initialize
\(\phi_0^{(0)},\phi_1^{(0)}\in\mathbb{R}^d\), with biases \(0\) and \(\pi\), respectively. Writing
\(\phi^{(t)}=[\phi_0^{(t)};\phi_1^{(t)}]\), each of \(N_{\mathrm{blk}}\) residual blocks applies
\begin{equation}
  \phi^{(t+1)}
  =
  \phi^{(t)}
  +
  \mathcal{P}_t\!\left(
    \mathcal{D}_t\!\left(
      [\cos\phi^{(t)};\,\sin\phi^{(t)}]
    \right)
  \right),
  \label{eq:phase}
\end{equation}
where \(\mathcal{D}_t\) is a depthwise \(k\times k\) convolution and \(\mathcal{P}_t\) is a pointwise convolution. The pointwise weights are initialized to zero, so the residual blocks initially act as the identity. The sine--cosine representation respects the periodicity of phase while providing the nonlinearity of the phase network. Spatial convolutions propagate information across neighboring locations, while the initial and pointwise convolutions mix information across modalities and features.

The final phase fields determine how two complex terms associated with each input feature combine:
\begin{equation}
  \widetilde\psi_p
  =
  \sqrt{1-x_p}\,e^{\mathrm{i}\phi_{0,p}}
  +
  \sqrt{x_p}\,e^{\mathrm{i}\phi_{1,p}},
  \qquad
  \psi_p
  =
  \frac{\widetilde\psi_p}
       {\lVert\widetilde\psi_p\rVert_2}
  \in\mathbb{C}^d .
  \label{eq:state}
\end{equation}
If \(\delta\phi_p=\phi_{1,p}-\phi_{0,p}\), then before normalization each component satisfies
\[
  |\widetilde\psi_p|^2
  =
  1+
  2\sqrt{x_p(1-x_p)}
  \cos\delta\phi_p .
\]
Thus, the observed value \(x_p\) controls the magnitudes of the two contributions, while their context-dependent phase difference controls constructive or destructive interference. The result is a nonlinear latent representation in which neighboring multimodal observations influence the state through the learned phases.

\subsection{Shared Born-Inspired Readout}
\label{sec:born}

The squared projections in Eq.~\eqref{eq:parsimonious_readout} are inspired by the Born rule, in which squared overlaps of normalized states give measurement probabilities~\citep{nielsenQuantumComputationQuantum2000}.
Squared overlaps between data-encoded quantum states also define kernels used for Gaussian-process regression~\citep{otten2020quantum} and classification with variational feature maps~\citep{jiang2025benchmarking}.
Here the projections give unnormalized source activations. We learn the factors \(U_\ell\) and enforce non-negative mixing weights by setting \(w_{c\ell}=v_{c\ell}^2\) for trainable \(v_{c\ell}\). We use \(r=2\) in both the X-ray and RGB-to-hyperspectral experiments because the squared magnitude of a complex overlap is the sum of its squared real and imaginary parts.

An unconstrained per-channel affine calibration maps the readout to the target scale,
\begin{equation}
  \widehat Y_{p,c}
  =
  s_c z_{p,c}+b_c .
  \label{eq:calibration}
\end{equation}
The per-channel scale factors and offsets add \(2n\) parameters. The non-negative factorization applies to \(z\) before calibration.
\section{Controlled Multimodal X-Ray Testbed}
\label{sec:problem}

\subsection{Data and Spectral Withholding}
\label{sec:dataset}

We simulate paired X-ray transmission (XRT) and fluorescence (XRF) data for 2000 phantoms, each containing 4--12 elements drawn from a pool of 20. Each phantom yields a single-channel XRT optical-density (OD) sinogram and a 751-channel XRF sinogram spanning 0--15~keV on the same \(48\times24\) grid of beam positions \(\tau\) and angles \(\theta\). The forward model accounts for incident-beam attenuation and assumes an unattenuated fluorescence path~\citep{diJointReconstructionXray2017,diOptimizationBasedApproach2016}. The noiseless XRF spectrum is
\begin{equation}
  F_{\tau\theta}(E)
  =
  \sum_e A_{e,\tau\theta}g_e(E),
  \label{eq:xrf}
\end{equation}
where \(g_e(E)\) is the fixed unit spectrum of element \(e\) and \(A_{e,\tau\theta}\geq0\) is its attenuation-weighted contribution along the ray. This known mixture lets us test whether the signatures learned from paired data align with the elemental spectra.

We use a 12.1~keV beam in the main setting and split the phantoms into 1400/200/400 training, validation, and test samples. Both modalities include Poisson counting noise and a constant background. Appendix~\ref{app:dataset} gives the ray-level equations and simulation details, including the 10 and 20~keV variants.

We reconstruct missing fluorescence channels from complete XRT and partial XRF. The two measurements can be acquired simultaneously, and transmission can provide a strong signal at short dwell times~\citep{kourousiasAdvancesSparseDynamic2023}. We retain a fraction \(\rho\) of the XRF channels at the two ends of the spectrum. In the main setting, \(\rho=1/2\) withholds 3.76--11.24~keV, including the principal K lines of Ti--Zn and the L lines of W and Au. Withholding these channels is a controlled limiting case. An energy-dispersive detector records the full spectrum at once, but at short dwell times the middle channels can be dominated by counting noise. Appendix~\ref{app:noisy_middle} adds them back as low-count measurements; Q-Spec-Phase then gives the lowest SAM and RMSE of all models when the middle channels have at most 10 counts per scaled unit.

The 17 inputs per ray consist of one XRT OD value and the first 16 scores from principal component analysis (PCA) of the retained XRF channels. We fit the PCA basis on training data separately for each retained fraction and beam energy. Appending the reference in Eq.~\eqref{eq:input_encoding} gives \(d=18\). The model predicts all 751 XRF channels, with the loss and evaluation restricted to the withheld interval. Appendix~\ref{app:dataset} gives the PCA scaling details.

\subsection{Model Configuration and Experimental Protocol}
\label{sec:setup}

For the 751 output channels, \(M=32\) shared quadratic forms give a readout with 26,336 parameters, compared with 500,166 for independent dense quadratic forms. The full model has 96,778 parameters. Appendix~\ref{app:model} gives the encoder configuration, parameter breakdown, and initialization.

Unless otherwise stated, experiments use the main setting of \(\rho=1/2\), 12.1~keV beam energy, and 1400 training samples. Component ablations and latent-source analysis use this configuration; the training-size experiment varies only the number of training samples.

\paragraph{Baselines.}
We compare with four learned baselines. A pointwise MLP implemented with \(1\times1\) convolutions has 96,562 parameters, closely matching Q-Spec-Phase while removing spatial context. A two-level U-Net~\citep{ronnebergerUNetConvolutionalNetworks2015} has 103,564 parameters and provides a similarly sized generic convolutional baseline. MST++~\citep{caiMSTMultistageSpectralwise2022} is a spectral-wise Transformer and winner of the NTIRE 2022 Spectral Reconstruction Challenge, while GMSR~\citep{wangGMSRGradientintegratedMamba2026} is a lightweight state-space model designed for efficient spectral reconstruction. We use the official implementations of MST++ and GMSR, modifying only their input and output dimensions for the 17-channel input and 751-channel target. Every learned model receives the same observations and is evaluated on the same withheld channels. A training-mean spectrum provides a non-learned reference that ignores the input.

\paragraph{Metrics and training.}
We report spectral angle mapper (SAM)~\citep{kruseSpectralImageProcessing1993a} for spectral shape, RMSE and PSNR for intensity error, and parameter count and inference latency for model complexity. All learned models use the same training protocol, fixed in advance without model-specific tuning. Appendix~\ref{app:protocol} gives the loss on the withheld channels, optimizer, checkpoint selection, and measurement protocols.

\section{Tests of the Parsimonious structured prior}
\label{sec:analysis}

We evaluate three aspects of the shared-source model in Section~\ref{sec:principle}. We test how the nonlinear phase representation and structured quadratic readout affect accuracy, how the architecture performs with limited training data, and whether its learned signatures align with the elements in the simulation.

\subsection{Component Ablations}
\label{sec:ablations}

Table~\ref{tab:ablation} compares the variants at the main X-ray setting using the same training protocol and five shared seeds. Q-Spec-Phase performs best on all three metrics. Appendix~\ref{app:ablations} gives the phase ablations and per-sample variability.

\begin{table}[t]
  \caption{Component ablations at the main X-ray setting. Values are mean $\pm$ standard deviation over five shared seeds. The Q-Spec-Phase row uses five of the ten runs summarized in Table~\ref{tab:main}.}
  \label{tab:ablation}
  \centering
  \small
  \begin{tabular}{lcccc}
    \toprule
    Model & SAM (rad) $\downarrow$ & RMSE $\downarrow$ & PSNR (dB) $\uparrow$ & Parameters \\
    \midrule
    Fixed phases & 0.2928 $\pm$ 0.0003 & 0.03358 $\pm$ 0.00006 & 29.48 $\pm$ 0.02 & 27,838 \\
    Affine phases & 0.1726 $\pm$ 0.0011 & 0.01578 $\pm$ 0.00015 & 36.04 $\pm$ 0.09 & 96,778 \\
    Linear readout & 0.1571 $\pm$ 0.0007 & 0.01310 $\pm$ 0.00012 & 37.65 $\pm$ 0.08 & 98,229 \\
    \midrule
    Q-Spec-Phase & 0.1457 $\pm$ 0.0013 & 0.01256 $\pm$ 0.00021 & 38.02 $\pm$ 0.15 & 96,778 \\
    \bottomrule
  \end{tabular}
\end{table}

\paragraph{Fixed phases.}
Fixing \(\phi_0=0\) and \(\phi_1=\pi\) at their initial values removes the contextual phase encoder. The resulting pointwise model has the largest drop in accuracy.

\paragraph{Affine phases.}
We replace the sine and cosine features in Eq.~\eqref{eq:phase} with the current phases and use 24 blocks to match Q-Spec-Phase's parameter count. The receptive field grows from 53 to 101 points.

\paragraph{Linear readout.}
We retain the phase encoder and map the normalized state to the output channels with an affine readout of comparable size. This tests the shared quadratic readout as a whole, including its non-negative source factorization.

\subsection{Training-Data Efficiency}
\label{sec:variations}

If the shared-source structure provides a useful structured prior, its benefit should be most apparent when training data are limited. We therefore train on nested subsets of 60, 120, 350, 700, and 1400 samples while keeping the validation and test sets fixed. Each setting uses five random seeds.

\begin{figure}[t]
  \centering
  \includegraphics[width=\textwidth]{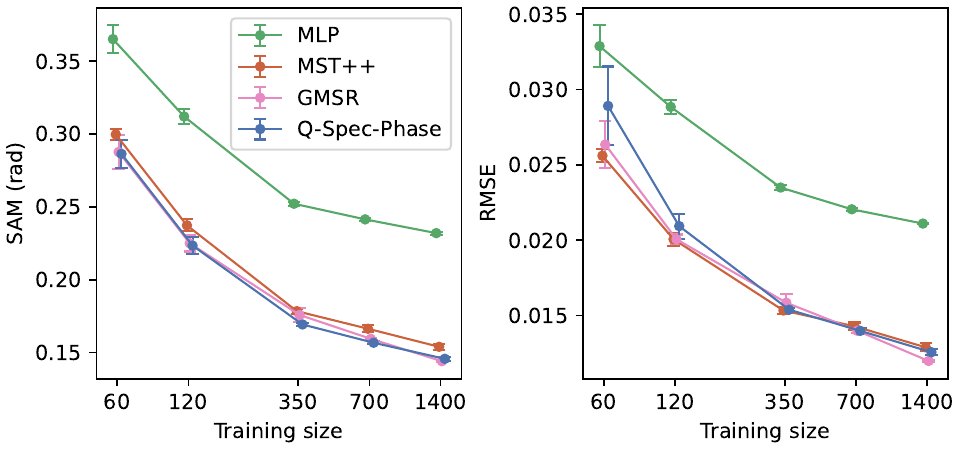}
  \caption{SAM and RMSE versus training-set size at $\rho=1/2$ and 12.1~keV. Values are mean $\pm$ standard deviation over five shared seeds. At 1400 training samples, these are five of the ten runs summarized in Table~\ref{tab:main}.}
  \label{fig:ntrain}
\end{figure}

Q-Spec-Phase achieves the lowest mean SAM at every tested training size from 60 through 700 samples (Figure~\ref{fig:ntrain}). Its largest margin over GMSR occurs at 350 samples, where SAM is 0.1693 versus 0.1758~rad, a 3.7\% reduction. Relative to MST++, Q-Spec-Phase lowers SAM by 4.4--5.9\% across all tested training sizes. At 1400 samples, Q-Spec-Phase and GMSR become nearly indistinguishable in SAM.

The RMSE results are more mixed: MST++ is best at 60 samples, Q-Spec-Phase is close to the best method at 120 and 350 samples, and leads at 700 samples. The clearest low-data advantage of Q-Spec-Phase is therefore in recovering spectral shape rather than absolute intensity.

\subsection{Latent-Source Recovery}
\label{sec:learned}

Across all five training runs, Q-Spec-Phase finds a matching component for each of the ten elements with fluorescence lines in the withheld band. The set of highest-intensity matches, one per element, accounts for 95.65--97.43\% of the scaled readout intensity in that band (Table~\ref{tab:components_summary}).

A match requires the component's spectral peak to lie near a tabulated fluorescence line and its activation across test phantoms to correlate most strongly with the presence of that same element. We train on paired XRT and XRF data and use elemental labels only to assess the matches. Appendix~\ref{app:learned} gives the matching procedure, individual matches for seed 42, and exact per-run values (Tables~\ref{tab:components} and~\ref{tab:components_seeds}).

\begin{table}[tbp]
  \caption{Latent-source recovery across five training runs. The Spearman range spans the selected matches across all runs. Matched intensity is the mean $\pm$ sample standard deviation across runs of the percentage of scaled readout intensity carried by these matches in the withheld band.}
  \label{tab:components_summary}
  \centering
  \small
  \begin{tabular}{ccc}
    \toprule
    Matched elements & Spearman correlation (range) & Matched intensity (\%) \\
    \midrule
    10\,/\,10 in every run & 0.792--0.863 & $96.56 \pm 0.73$ \\
    \bottomrule
  \end{tabular}
\end{table}

\section{Benchmark Comparisons}
\label{sec:eval}

\subsection{X-Ray Reconstruction at Full Training Size}
\label{sec:main}

Table~\ref{tab:main} compares reconstruction accuracy and model efficiency at 1400 training samples. Appendix Figures~\ref{fig:spectra_sparse}, \ref{fig:spectra_mixed}, and~\ref{fig:spectra_rich} show sinogram-mean spectra and residuals for phantoms with 4, 8, and 12 elements.

\begin{table}[htbp]
  \caption{Main X-ray benchmark at $\rho=1/2$, 1400 training samples, and 12.1~keV. Accuracy metrics are mean $\pm$ standard deviation over ten seeds. At this setting, the ablations and the training-size, measured-fraction, and beam-energy sweeps use a shared five-seed subset. Latency is measured at batch size 1.}
  \label{tab:main}
  \centering
  \small
  \begin{tabular}{lccccc}
    \toprule
    Model & SAM (rad) $\downarrow$ & RMSE $\downarrow$ & PSNR (dB) $\uparrow$ & Parameters & Latency (ms) \\
    \midrule
    Training mean & 1.0338 & 0.09341 & 20.59 & -- & -- \\
    \midrule
    MLP & 0.2321 $\pm$ 0.0010 & 0.02110 $\pm$ 0.00009 & 33.51 $\pm$ 0.04 & 96,562 & 0.058 \\
    U-Net & 0.5147 $\pm$ 0.0250 & 0.06359 $\pm$ 0.00588 & 23.97 $\pm$ 0.79 & 103,564 & 0.194 \\
    MST++ & 0.1533 $\pm$ 0.0017 & 0.01282 $\pm$ 0.00020 & 37.84 $\pm$ 0.13 & 1,824,411 & 5.282 \\
    GMSR & 0.1437 $\pm$ 0.0011 & 0.01194 $\pm$ 0.00013 & 38.46 $\pm$ 0.10 & 254,649 & 1.935 \\
    Q-Spec-Phase & 0.1455 $\pm$ 0.0012 & 0.01254 $\pm$ 0.00019 & 38.03 $\pm$ 0.13 & 96,778 & 0.673 \\
    \bottomrule
  \end{tabular}
\end{table}

GMSR achieves the best mean accuracy at full training size, with 0.1437~rad SAM, 0.01194 RMSE, and 38.46~dB PSNR. Q-Spec-Phase reaches 0.1455~rad, 0.01254, and 38.03~dB, respectively, while using 38\% as many parameters and 35\% of the inference latency. Thus, its SAM is within 0.0018~rad of GMSR while reducing the model from 254,649 to 96,778 parameters.

Q-Spec-Phase outperforms MST++ on all three reconstruction metrics while using only 5.3\% of its parameters and 13\% of its latency. Relative to the similarly sized pointwise MLP, it lowers SAM by 37\%, RMSE by 41\%, and raises PSNR by 4.52~dB, showing that the gain is not explained by parameter count alone. The similarly sized U-Net performs substantially worse in this configuration.
Its higher training loss relative to the MLP is consistent with underfitting in a configuration that starts with seven feature channels and allocates 92\% of its parameters to the final upsampling layer.

Together with the training-size sweep in Section~\ref{sec:variations}, these results show a transition in the accuracy--efficiency tradeoff: Q-Spec-Phase has its clearest spectral-shape advantage when data are limited, while at the full training size it approaches the strongest baseline with a substantially smaller model. Appendix~\ref{app:variations} reports results across retained fractions (Figure~\ref{fig:ratio}) and beam energies (Table~\ref{tab:energy}).

\subsection{RGB-to-Hyperspectral Reconstruction}
\label{sec:beyond}

We next test whether the same architectural principle transfers to a different sensing problem. Q-Spec-Phase is trained to reconstruct 31-band hyperspectral images from three-channel RGB observations on NTIRE2020-Clean~\citep{aradNTIRE2020Challenge2020}, CAVE~\citep{yasumaGeneralizedAssortedPixel2010}, and Harvard~\citep{chakrabartiStatisticsRealworldHyperspectral2011}. The model uses the architecture of Section~\ref{sec:model}, with the three RGB values and appended reference giving a four-component state. We use the GMSR~\citep{wangGMSRGradientintegratedMamba2026} training and evaluation procedure and average results over five seeds (Appendix~\ref{app:rgb_protocol}).

\begin{table}[t]
  \caption{RGB-to-hyperspectral reconstruction on three public benchmarks. Each target contains 31 spectral bands. Published baseline values are from Tables~1 and~2 of \citet{wangGMSRGradientintegratedMamba2026}; Q-Spec-Phase values are mean $\pm$ standard deviation over five seeds. Bold marks the best value in each column.}
  \label{tab:benchmark}
  \centering
  \small
  \setlength{\tabcolsep}{3pt}
  \begin{tabular}{@{}lccccccc@{}}
    \toprule
    & Parameters
    & \multicolumn{2}{c}{NTIRE2020-Clean~\citep{aradNTIRE2020Challenge2020}}
    & \multicolumn{2}{c}{CAVE~\citep{yasumaGeneralizedAssortedPixel2010}}
    & \multicolumn{2}{c}{Harvard~\citep{chakrabartiStatisticsRealworldHyperspectral2011}} \\
    \cmidrule(lr){3-4} \cmidrule(lr){5-6} \cmidrule(lr){7-8}
    Method & (thousands) & PSNR (dB) $\uparrow$ & SAM ($^\circ$) $\downarrow$ & PSNR (dB) $\uparrow$ & SAM ($^\circ$) $\downarrow$ & PSNR (dB) $\uparrow$ & SAM ($^\circ$) $\downarrow$ \\
    \midrule
    MSCNN~\citep{yanAccurateSpectralSuperResolution2018} & 26,700 & 36.91 & 2.30 & 27.03 & 9.96 & 29.99 & 10.31 \\
    HRNet~\citep{zhaoHierarchicalRegressionNetwork2020} & 3,170 & 38.70 & 1.80 & 28.19 & 7.86 & 30.79 & 7.63 \\
    HSRnet~\citep{heSpectralResponseFunctionGuided2022} & 683 & 39.13 & 2.10 & 27.02 & 9.54 & 31.10 & 7.41 \\
    AGD-Net~\citep{zhuDeepAmendedGradient2021} & 386 & 40.14 & 1.74 & 28.01 & 7.66 & 27.74 & 14.50 \\
    MST++~\citep{caiMSTMultistageSpectralwise2022} & 1,620 & 38.09 & 1.70 & 24.61 & 13.10 & 30.03 & 9.91 \\
    RepCPSI~\citep{wuRepCPSICoordinatePreservingProximity2023} & 2,080 & 41.32 & 1.66 & 29.89 & 6.19 & 30.93 & 10.10 \\
    FSDFF~\citep{tanFrequencySpatialDomainFeature2024} & 17,300 & 40.63 & 1.67 & 29.75 & 6.74 & 30.64 & 8.07 \\
    GMSR~\citep{wangGMSRGradientintegratedMamba2026} & 45 & \textbf{41.44} & \textbf{1.54} & 30.05 & 5.81 & 31.30 & 7.85 \\
    \midrule
    Q-Spec-Phase & 8.71 & 39.77 $\pm$ 0.14 & 1.83 $\pm$ 0.05 & \textbf{30.79} $\pm$ 0.24 & \textbf{5.80} $\pm$ 0.15 & \textbf{32.71} $\pm$ 0.20 & \textbf{7.26} $\pm$ 0.59 \\
    \bottomrule
  \end{tabular}
\end{table}

With 8,710 parameters, Q-Spec-Phase is substantially smaller than every comparison method in Table~\ref{tab:benchmark}; the next-smallest, GMSR, has approximately five times as many parameters. On CAVE, Q-Spec-Phase reaches 30.79~dB PSNR and \(5.80^\circ\) SAM, compared with the previous best values of 30.05~dB and \(5.81^\circ\). On Harvard, it reaches 32.71~dB and \(7.26^\circ\), improving the best published PSNR in the table by 1.41~dB and also obtaining the lowest SAM.

On the larger NTIRE2020-Clean dataset, GMSR performs best at 41.44~dB and \(1.54^\circ\), while Q-Spec-Phase reaches 39.77~dB and \(1.83^\circ\). Thus, the compact architecture does not dominate across all data regimes. Notably, CAVE and Harvard provide only 28 and 46 training images, respectively, compared with 450 for NTIRE2020-Clean. The strong performance on these smaller datasets is consistent with the low-data behavior observed in the X-ray training-size sweep, although differences among the datasets prevent attributing the result to training-set size alone.

Overall, the RGB-to-hyperspectral results show that the Q-Spec-Phase design is not tied to partial XRF completion: the same phase-based representation and shared quadratic readout remain competitive when the input is a distinct three-channel sensing modality and no target spectral channels are observed.

\section{Discussion and Conclusion}
\label{sec:conclusion}

We introduced Q-Spec-Phase as a parsimonious structured prior for high-dimensional spectral reconstruction. The architecture maps partial or physically distinct observations to a normalized phase-based representation and uses shared low-rank PSD quadratic forms to produce non-negative latent activations. In the X-ray setting, this structure reduces the quadratic readout parameter count by a factor of 19. The component ablations show that both the nonlinear phase representation and the structured quadratic readout improve reconstruction relative to their matched alternatives, while the training-size sweep shows the clearest advantage in spectral shape when paired data are limited.

The controlled X-ray simulation also allows the learned representation to be examined directly. Across five random seeds, the dominant learned signatures align with all ten elemental sources represented in the withheld spectral interval and account for more than 95\% of the scaled readout intensity. At full training size, GMSR achieves the best mean X-ray accuracy, while Q-Spec-Phase approaches its spectral angle with 38\% as many parameters and lower inference latency. On RGB-to-hyperspectral reconstruction, the same architecture remains competitive with substantially larger models and achieves the best PSNR among the compared methods on CAVE and Harvard. Together, these results suggest that the shared-source bias is particularly useful when the target has compact spectral structure and training data are limited.

We plan to validate Q-Spec-Phase on paired XRT and XRF measurements, testing reconstruction accuracy and element alignment in the presence of fluorescence self-absorption. Comparing joint inputs with partial XRF alone at fixed beam energy would quantify the benefit of transmission. We will also test non-negative channel gains and a non-negative background spectrum to preserve the source-mixture structure through output calibration.

Overall, Q-Spec-Phase provides a compact way to connect multimodal observations to a shared source representation through learned phase interference and low-rank quadratic features. The results indicate that this structure can trade architectural prior knowledge for parameter and data efficiency while retaining a latent representation that is meaningful in a setting with known physical sources.

\bibliography{reference}

\appendix
\numberwithin{table}{section}
\numberwithin{figure}{section}
\numberwithin{equation}{section}

\section{Dataset Details}
\label{app:dataset}

\paragraph{Phantoms.} The dataset comprises 2000 samples, each generated from a random phantom on a $48\times48$ grid of $8.33~\mu\mathrm{m}$ pixels (a $400~\mu\mathrm{m}$ field) containing 4 to 12 elements from a pool of 20 (O, Na, Mg, Al, Si, P, S, Cl, K, Ca, Ti, Cr, Mn, Fe, Ni, Cu, Zn, W, Au, Pb). Each element map is a sum of 1 to 4 primitives (Gaussian blob, disk, ring, bar, ellipse, cluster of small grains, linear gradient) with amplitudes drawn uniformly from $[0.3, 3.0]$~g\,cm$^{-3}$. We mask each phantom to a circular field of view and fix the data split by random seed 42.

\paragraph{Ray-level forward model.} Let \(\eta_{e,j}\) denote the concentration of element \(e\) in pixel \(j\), \(L_j\) the length of ray \((\tau,\theta)\) through that pixel, and \(\mu_e(E_0)\) the mass attenuation coefficient at beam energy \(E_0\). The XRT optical density is
\begin{equation}
  D_{\tau\theta}=-\ln\frac{I_{\tau\theta}}{I_0}=\sum_j\mu_j L_j,
  \qquad
  \mu_j=\sum_e\mu_e(E_0)\eta_{e,j},
  \label{eq:od}
\end{equation}
where \(I_0\) and \(I_{\tau\theta}\) are the incident and transmitted intensities. The XRF coefficient in Eq.~\eqref{eq:xrf} includes attenuation of the incident beam along the same ray,
\begin{equation}
  A_{e,\tau\theta}
  =
  \sum_j L_j
  \exp\!\left(-\sum_{j'\prec j}\mu_{j'}L_{j'}\right)\eta_{e,j},
  \label{eq:xrf_ray_weight}
\end{equation}
where \(j'\prec j\) denotes pixels upstream of \(j\). Cross sections and fluorescence line energies are taken from xraylib~\citep{schoonjansXraylibLibraryXraymatter2011}.

\paragraph{Unit spectra.} The unit spectrum $g_e$ of Eq.~\eqref{eq:xrf} is
\begin{equation}
  g_e(E) = \sum_{\lambda} \sigma_{e,\lambda}(E_0)\, \mathcal{N}\bigl(E;\, E_{e,\lambda},\, \Gamma^2(E_{e,\lambda})\bigr),
  \qquad \Gamma^2(E) = \Gamma_0^2 + \varepsilon F_{\mathrm{Fano}} E,
  \label{eq:unit}
\end{equation}
summed over 22 fluorescence lines, with $\sigma_{e,\lambda}(E_0)$ the XRF production cross section of fluorescence line $\lambda$ at the beam energy, $\Gamma_0$ set by a 100~eV full width at half maximum, $\varepsilon = 3.58$~eV the mean energy per electron--hole pair, and $F_{\mathrm{Fano}} = 0.114$ the Fano factor. The width $\Gamma(E)$ follows the detector resolution model of \citet{soleMultiplatformCodeAnalysis2007}.

\paragraph{Scan.} We scan each phantom at 48 beam positions and 24 rotation angles, which run from $3^\circ$ to $363^\circ$ in equal steps, so the last angle repeats the first. The detector channels are spaced 20~eV apart.

\paragraph{Beam energy.} The main setting of 12.1~keV matches the experiment of \citet{diJointReconstructionXray2017}. We use the same phantoms and splits at 10, 12.1, and 20~keV. A fluorescence line is excited only when its absorption edge lies below the beam energy, so the beam energy sets which fluorescence lines appear. At 10~keV, W, Au, and Pb emit only M lines. At 12.1~keV, the W L lines and the Au L$_3$ lines appear, and at 20~keV, all L lines are excited.

\paragraph{Noise.} We add Poisson counting noise to both sinograms and scale them by $a_D$ and $a_F$, the 99.9th percentiles of $D$ and $F$ over the training samples,
\begin{align}
  N_{\mathrm{XRF}}\,\tilde{F} &\sim \mathrm{Poisson}\bigl(N_{\mathrm{XRF}}\,(F/a_F + B)\bigr),
  \label{eq:noise_xrf} \\
  \tilde{D} &= -\frac{1}{a_D}\ln\frac{I}{N_{\mathrm{XRT}}}, \quad I \sim \mathrm{Poisson}\bigl(N_{\mathrm{XRT}}\,(e^{-D} + B)\bigr),
  \label{eq:noise_xrt}
\end{align}
where tildes mark the noisy, scaled data and $B = 5\times10^{-3}$ is a background floor. The incident count $N_{\mathrm{XRT}} = 10^7$ corresponds to a 1~ms dwell at $10^{10}$ photons\,s$^{-1}$, the low end of synchrotron XRF microscopy flux~\citep{pushieXrayFluorescenceMicroscopy2022}, and $N_{\mathrm{XRF}} = 10^3$ places the brightest sinogram point at about $3\times10^4$ counts, as in the measured sinogram of \citet{diJointReconstructionXray2017}. The background limits the measurable OD to $-\ln B \approx 5.3$, so the beam energy also sets how much information the transmission sinogram carries.

In Eq.~\eqref{eq:noise_xrt}, we truncate $I / N_{\mathrm{XRT}}$ at 1, which keeps the OD non-negative. The background $B$ is in scaled XRF units in Eq.~\eqref{eq:noise_xrf} and a fraction of the incident beam in Eq.~\eqref{eq:noise_xrt}. The brightest sinogram point in the clean training data sums to 31.2 in scaled units, so matching it to $3\times10^4$ counts gives about 960 counts per scaled unit, which we round to $N_{\mathrm{XRF}} = 10^3$.

\paragraph{PCA preprocessing.} We scale each PCA score using percentiles of the training scores and clip it to \([0,1]\). In the main setting, the first 16 components explain 96.6\% of the variance in the noisy retained training spectra.

\section{Implementation Details}
\label{app:implementation}

\subsection{Model}
\label{app:model}

\paragraph{Configuration.} With $5\times5$ kernels and 12 residual blocks, the receptive field is 53 points and spans all 48 beam positions and 24 angles, and 32 shared components cover the 20 elements and the background with margin. The model has 96,778 parameters, with 68,940 in the phase network (16,236 in the initial convolution and 52,704 in the blocks), 26,336 in the shared quadratic readout (2,304 in the factors $U_\ell$ and 24,032 in the weights $w_{c\ell}$), and 1,502 in the output scale and bias.

\paragraph{Initialization.} We draw the weights of the initial phase convolution from $\mathcal{N}(0, 10^{-4})$ and set its biases to $0$ for $\phi_0$ and $\pi$ for $\phi_1$, so $\psi$ starts near $\sqrt{1-x} - \sqrt{x}$ before normalization. We initialize the pointwise convolution of each residual block to zero, so every block starts as the identity. We draw the entries of $U_\ell$ from $\mathcal{N}(0, 9.25\times10^{-4})$ and the parameters whose squares give $w_{c\ell}$ from $\mathcal{N}(0, 1/32)$. We initialize the output scale to the ratio of the 99th percentile of the absolute target to that of $|z_c|$ over training batches, truncated to $[0.01, 100]$, and the bias to zero.

\paragraph{Repeated angle.} The last angle of the sinogram repeats the first (Appendix~\ref{app:dataset}). The phase network runs on the distinct angles and copies the phases of the first angle into the last angle, so both copies of the same projection share one set of phases.

\subsection{X-Ray Metrics and Training}
\label{app:protocol}

\paragraph{Metrics.} We compute all metrics at the missing channels of the 400 test samples, in the scaled space, against the noisy targets $\tilde{F}_{\tau\theta}$, and pool them over all test points. The spectral angle mapper (SAM)~\citep{kruseSpectralImageProcessing1993a} is the angle in radians between the predicted and target spectra treated as vectors, averaged over the points whose target norm exceeds $10^{-3}$. It is invariant to the lengths of the vectors and so measures spectral shape. The root-mean-square error (RMSE) over all missing channels and points measures intensity errors on the absolute scale, and the peak signal-to-noise ratio, $\mathrm{PSNR} = 10\log_{10}(1/\mathrm{MSE})$ with data range 1, expresses the same mean squared error (MSE) in decibels. We report the mean and standard deviation over seeds. Latency is the median time of one forward pass of a single input at batch size 1 in 32-bit floating point, over 500 runs after 50 warm-up runs on one NVIDIA RTX PRO 6000 Blackwell Server Edition GPU.

\paragraph{Training.} The loss on the missing channels is the L1 error plus 0.1 times the mean spectral angle and 0.1 times the L1 error of the first differences along the channel axis. The optimizer is AdamW~\citep{loshchilovFixingWeightDecay2018} with learning rate $10^{-3}$ and weight decay $10^{-5}$, with linear warm-up over 10 epochs followed by cosine decay to zero. We train for 300 epochs at batch size 4 with gradient clipping at norm 1 and evaluate the checkpoint with the lowest validation loss.

\subsection{RGB Benchmark Protocol}
\label{app:rgb_protocol}

\paragraph{Data.} We use the paired RGB images from NTIRE2020-Clean. For CAVE and Harvard, we synthesize RGB with the Nikon D700 spectral response, apply per-image min--max scaling, and quantize to 8 bits. We scale RGB intensities to \([0,1]\) for all three datasets. The training and evaluation sets contain 450 and 10 images for NTIRE2020-Clean, 28 and 4 for CAVE, and 46 and 4 for Harvard. The NTIRE2020-Clean evaluation images have prefix \texttt{ARAD\_HS\_} and IDs 0451, 0453, 0455, 0456, 0457, 0459, 0462, 0463, 0464, and 0465. The CAVE evaluation scenes are \texttt{stuffed\_toys\_ms}, \texttt{superballs\_ms}, \texttt{thread\_spools\_ms}, and \texttt{watercolors\_ms}. The Harvard evaluation scenes are \texttt{imgh0} through \texttt{imgh3}.

\paragraph{Training and checkpoint selection.} We apply the phase encoder to all image columns and use \(d=4\), \(M=32\), and \(r=2\), giving 8,710 parameters. We train for 100 epochs with an L1 loss, Adam, batch size 20, and \(128\times128\) patches extracted at stride 64. The learning rate is \(10^{-4}(1-t/10^8)^{1.5}\), where \(t\) counts optimizer steps. We select the checkpoint with the highest mean PSNR over patches from the same evaluation images used to compute the full-image scores in Table~\ref{tab:benchmark}.

\paragraph{Evaluation.} Following \citet{wangGMSRGradientintegratedMamba2026}, we reconstruct with \(128\times128\) tiles and average predictions where a second tiling, offset by 64 pixels along both axes, overlaps the first. We average the predictions from the original and vertically flipped inputs after restoring their orientation, then clip to \([0,1]\). For each band, we compute PSNR using the target band's maximum and the mean squared error over its pixels. We compute SAM in degrees as the angle between the flattened predicted and target spatial maps of each band. We average both metrics over bands and then over evaluation images. Table~\ref{tab:benchmark} reports the mean and sample standard deviation over seeds 42, 1337, 3407, 2333, and 1024.

\section{Extended Results}
\label{app:results}

\subsection{Main Setting}
\label{app:main}
\suppressfloats[t]

\begin{figure}[tbp]
  \centering
  \includegraphics[width=\textwidth]{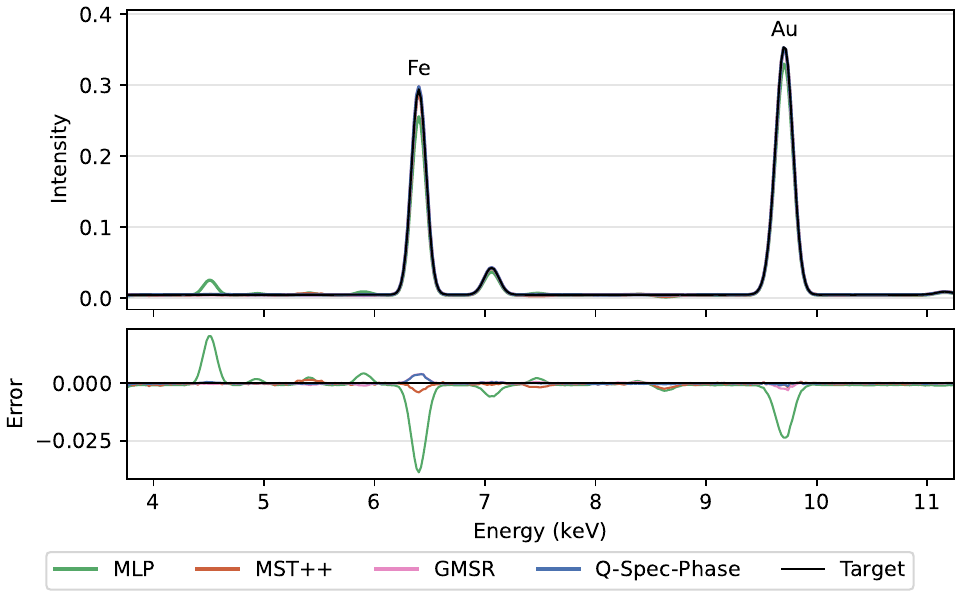}
  \caption{Sinogram-mean spectra of a test sample with 4 elements. The elements are Mg, Fe, Au, and Pb. The spectra cover the missing block at the main setting with seed 42. The top panel shows the noisy target and predictions, with each element marked at its principal line. The bottom panel shows each prediction minus the target.}
  \label{fig:spectra_sparse}
\end{figure}

\begin{figure}[tbp]
  \centering
  \includegraphics[width=\textwidth]{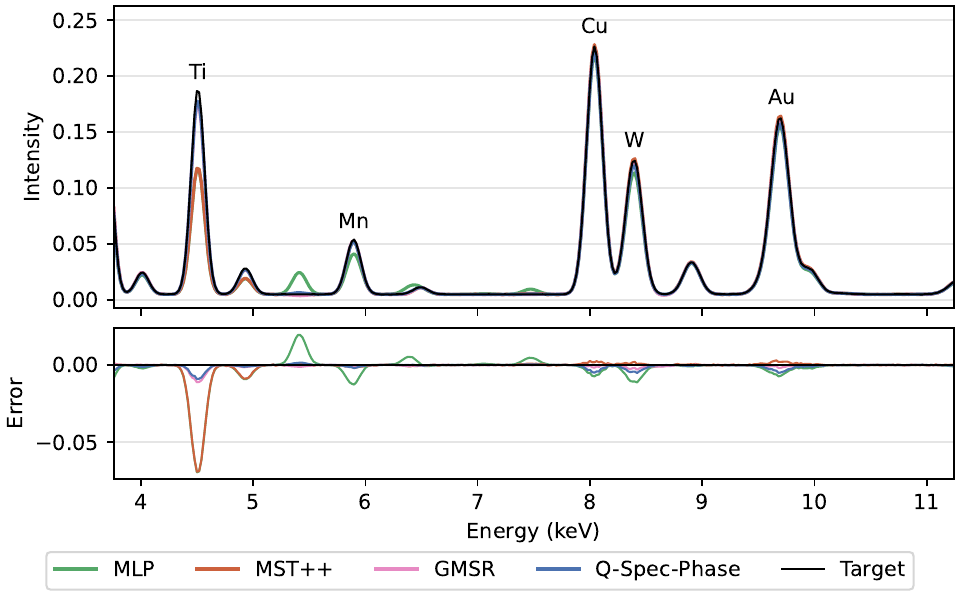}
  \caption{Sinogram-mean spectra of a test sample with 8 elements. The elements are P, Cl, Ca, Ti, Mn, Cu, W, and Au. The setting and panels are as in Figure~\ref{fig:spectra_sparse}.}
  \label{fig:spectra_mixed}
\end{figure}

\begin{figure}[tbp]
  \centering
  \includegraphics[width=\textwidth]{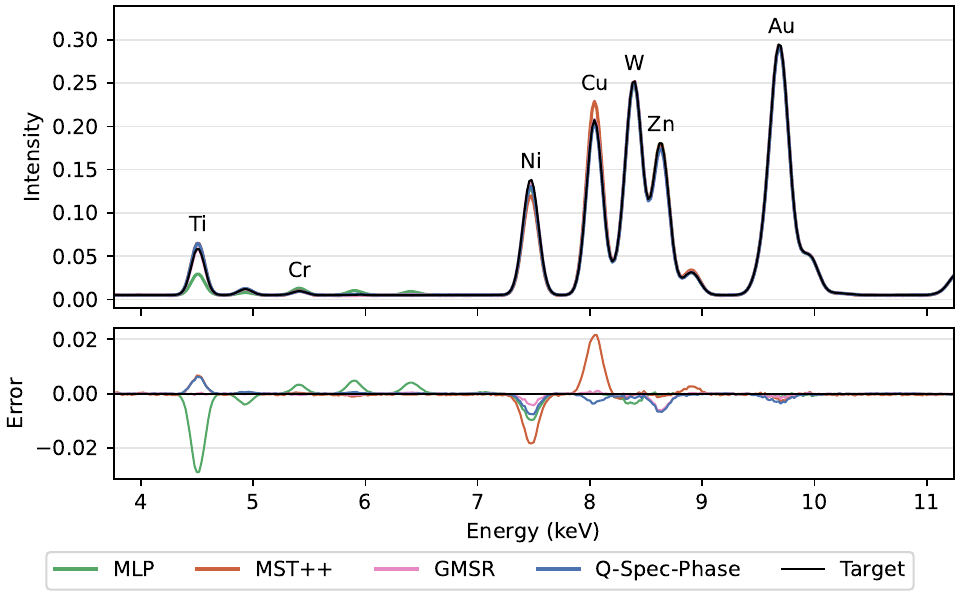}
  \caption{Sinogram-mean spectra of a test sample with 12 elements. The elements are O, Mg, Si, P, Ti, Cr, Ni, Cu, Zn, W, Au, and Pb. The setting and panels are as in Figure~\ref{fig:spectra_sparse}.}
  \label{fig:spectra_rich}
\end{figure}

Figures~\ref{fig:spectra_sparse}--\ref{fig:spectra_rich} show the predicted and target spectra of three test samples with 4, 8, and 12 elements.

\subsection{Measured Fraction and Beam Energy}
\label{app:variations}

\begin{figure}[t]
  \centering
  \includegraphics[width=\textwidth]{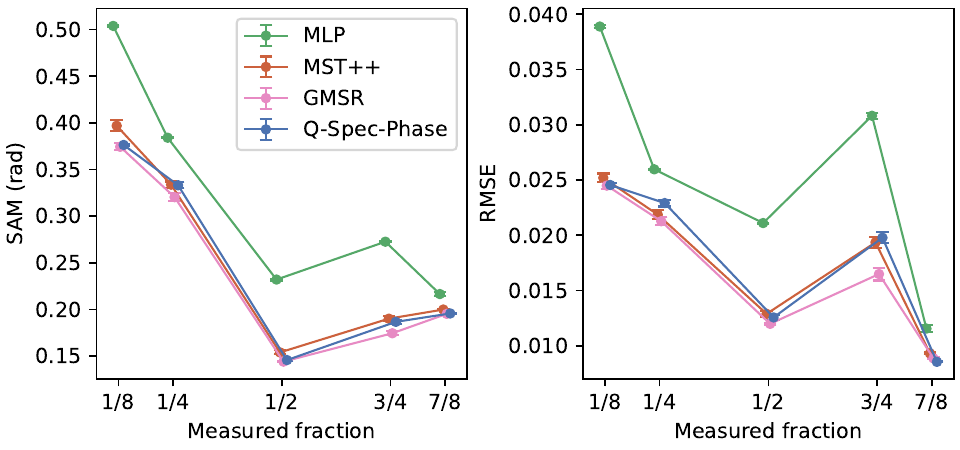}
  \caption{SAM and RMSE versus measured fraction at 1400 training samples and 12.1~keV. Values are mean $\pm$ standard deviation over five shared seeds. At $\rho=1/2$, these are five of the ten runs summarized in Table~\ref{tab:main}.}
  \label{fig:ratio}
\end{figure}

\paragraph{Measured fraction.} As the measured fraction $\rho$ rises through 1/8, 1/4, 1/2, 3/4, and 7/8, the missing block narrows to 0.94--14.06, 1.88--13.12, 3.76--11.24, 5.62--9.36, and 6.56--8.42~keV. We compute the metrics over the missing block, so each fraction scores a different set of channels. GMSR and Q-Spec-Phase have the two lowest SAM values at every fraction (Figure~\ref{fig:ratio}). Q-Spec-Phase matches GMSR at $\rho = 1/8$ and 1/2, and lies 0.0004~rad behind at 7/8 and 0.012--0.013~rad behind at 1/4 and 3/4 (0.3330 against 0.3203~rad and 0.1866 against 0.1744~rad). The SAM of the U-Net falls from 0.5886 to 0.3375~rad between $\rho = 1/8$ and 7/8.

As $\rho$ rises from 1/8 to 1/2 and more channels are measured, the SAM of every learned model falls (0.3762, 0.3330, and 0.1457~rad for Q-Spec-Phase). At $\rho = 7/8$, the block is flanked by strong measured fluorescence lines of elements whose other fluorescence lines fall inside it, such as Fe K$\alpha$ (6.40~keV) below the missing Fe K$\beta$ (7.06~keV) and Cu K$\beta$ (8.91~keV) above the missing Cu K$\alpha$ (8.05~keV). Eq.~\eqref{eq:xrf} ties all fluorescence lines of an element to one weight $A_{e,\tau\theta}$, so these measured fluorescence lines fix the missing ones, and the RMSE of every learned model falls to its lowest value. In RMSE, Q-Spec-Phase matches GMSR at $\rho = 1/8$, GMSR is lowest from 1/4 to 3/4, and at 7/8 Q-Spec-Phase has the lowest of all models, 0.00854 against 0.00887 for GMSR. Its shared quadratic readout has an analogous structure, with a single activation scaling each component's spectral signature across channels.

SAM behaves differently at high fractions. For Q-Spec-Phase, GMSR, and MST++, it is lowest at $\rho = 1/2$ and higher at 3/4 and 7/8. The noisy targets set a lower bound on SAM. Where the fluorescence in the missing block is zero, the target is $B$ plus counting noise of variance $B/N_{\mathrm{XRF}}$ per channel (Eq.~\eqref{eq:noise_xrf}), so a prediction equal to the clean spectrum still has an angle of about $\arctan\bigl(1/\sqrt{N_{\mathrm{XRF}}\,B}\bigr) \approx 0.42$~rad to the target, whatever the model. A narrower block holds the fluorescence lines of fewer elements, so more of its points have zero fluorescence in the block, and SAM rises toward this bound while RMSE falls. From $\rho = 1/2$ to 7/8, the RMSE of Q-Spec-Phase falls from 0.01256 to 0.00854 and its SAM rises from 0.1457 to 0.1956~rad. At 7/8, the SAM values of Q-Spec-Phase, GMSR, and MST++ lie within 0.005~rad of one another (0.1952--0.1998~rad), with a standard deviation of 0.0001~rad across seeds for Q-Spec-Phase and GMSR, as expected when the targets set the lower bound.

\paragraph{Beam energy.} With the sinograms computed from the same phantoms at 10, 12.1, and 20~keV, the SAM of the MLP, MST++, GMSR, and Q-Spec-Phase falls as the beam energy rises, from 0.1766 to 0.1457 and 0.1366~rad for Q-Spec-Phase, from 0.1740 to 0.1440 and 0.1415~rad for GMSR, and from 0.1826 to 0.1539 and 0.1431~rad for MST++ (Table~\ref{tab:energy}). This decrease follows the transmission, which rises with beam energy. The background limits the measurable OD to about 5.3, so the OD is measurable at 24\%, 32\%, and 80\% of sinogram points at 10, 12.1, and 20~keV. The MLP, which reads the input point by point, gains the most, with SAM falling by 25\% from 0.2838 to 0.2133~rad. Of the other three models, Q-Spec-Phase gains the most, 23\%, against 22\% for MST++ and 19\% for GMSR, so it draws more on the transmission than GMSR does. It matches GMSR at 10 and 12.1~keV and has the lowest SAM at 20~keV, 3.5\% below GMSR. In RMSE, Q-Spec-Phase lies within 5\% of GMSR, the lowest, at 10 and 12.1~keV and matches it at 20~keV.

\begin{table}[t]
  \caption{Results at three beam energies. Values are mean $\pm$ standard deviation over five shared seeds at $\rho=1/2$ and 1400 training samples. The 12.1~keV rows use five of the ten runs summarized in Table~\ref{tab:main}.}
  \label{tab:energy}
  \centering
  \small
  \begin{tabular}{lccc}
    \toprule
    Model & SAM (rad) $\downarrow$ & RMSE $\downarrow$ & PSNR (dB) $\uparrow$ \\
    \midrule
    \multicolumn{4}{l}{\textit{10~keV}} \\
    \midrule
    Training mean & 1.0385 & 0.09059 & 20.86 \\
    MLP & 0.2838 $\pm$ 0.0008 & 0.02219 $\pm$ 0.00020 & 33.08 $\pm$ 0.08 \\
    U-Net & 0.4995 $\pm$ 0.0438 & 0.05983 $\pm$ 0.01297 & 24.61 $\pm$ 1.75 \\
    MST++ & 0.1826 $\pm$ 0.0013 & 0.01293 $\pm$ 0.00021 & 37.77 $\pm$ 0.14 \\
    GMSR & 0.1740 $\pm$ 0.0015 & 0.01279 $\pm$ 0.00009 & 37.87 $\pm$ 0.06 \\
    Q-Spec-Phase & 0.1766 $\pm$ 0.0012 & 0.01331 $\pm$ 0.00017 & 37.52 $\pm$ 0.11 \\
    \midrule
    \multicolumn{4}{l}{\textit{12.1~keV}} \\
    \midrule
    Training mean & 1.0338 & 0.09341 & 20.59 \\
    MLP & 0.2320 $\pm$ 0.0010 & 0.02110 $\pm$ 0.00004 & 33.52 $\pm$ 0.02 \\
    U-Net & 0.5136 $\pm$ 0.0062 & 0.06213 $\pm$ 0.00496 & 24.16 $\pm$ 0.71 \\
    MST++ & 0.1539 $\pm$ 0.0021 & 0.01289 $\pm$ 0.00027 & 37.80 $\pm$ 0.17 \\
    GMSR & 0.1440 $\pm$ 0.0007 & 0.01198 $\pm$ 0.00009 & 38.43 $\pm$ 0.06 \\
    Q-Spec-Phase & 0.1457 $\pm$ 0.0013 & 0.01256 $\pm$ 0.00021 & 38.02 $\pm$ 0.15 \\
    \midrule
    \multicolumn{4}{l}{\textit{20~keV}} \\
    \midrule
    Training mean & 1.0200 & 0.09631 & 20.33 \\
    MLP & 0.2133 $\pm$ 0.0012 & 0.01979 $\pm$ 0.00013 & 34.07 $\pm$ 0.06 \\
    U-Net & 0.5059 $\pm$ 0.0279 & 0.06704 $\pm$ 0.00781 & 23.52 $\pm$ 1.00 \\
    MST++ & 0.1431 $\pm$ 0.0026 & 0.01237 $\pm$ 0.00046 & 38.16 $\pm$ 0.32 \\
    GMSR & 0.1415 $\pm$ 0.0008 & 0.01229 $\pm$ 0.00024 & 38.21 $\pm$ 0.17 \\
    Q-Spec-Phase & 0.1366 $\pm$ 0.0017 & 0.01242 $\pm$ 0.00038 & 38.12 $\pm$ 0.26 \\
    \bottomrule
  \end{tabular}
\end{table}

\subsection{Noisy Middle Channels}
\label{app:noisy_middle}

Whereas the main setting withholds the middle channels, here we add them to the input as a Poisson measurement at $N_{\mathrm{XRF}} = 1$, 3, 10, $10^2$, and $10^3$, drawn from the noiseless XRF spectra as in Eq.~\eqref{eq:noise_xrf}, independently of the targets. The other channels and the OD keep the noise of the main setting ($N_{\mathrm{XRF}} = 10^3$, $N_{\mathrm{XRT}} = 10^7$). The input consists of the OD and the first 16 principal-component scores of all 751 channels, with the basis fitted only on the training targets. The non-learned reference is the noisy measurement itself (in place of the training mean). The targets and metrics are those of the main setting.

\begin{figure}[t]
  \centering
  \includegraphics[width=\textwidth]{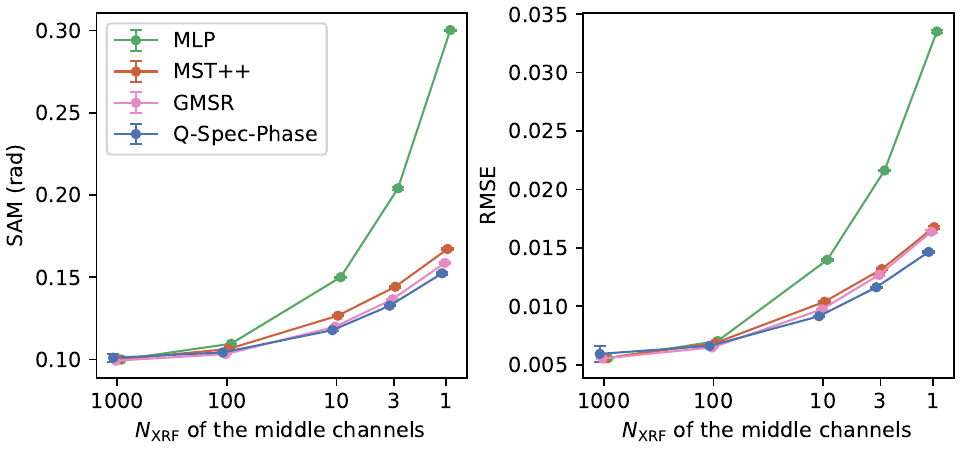}
  \caption{SAM and RMSE versus $N_{\mathrm{XRF}}$ of the middle channels. Values are mean $\pm$ standard deviation over 5 seeds at 1400 training samples and 12.1~keV.}
  \label{fig:noisy_middle}
\end{figure}

At $N_{\mathrm{XRF}} = 1$, 3, and 10, Q-Spec-Phase has the lowest SAM and RMSE of all models (Figure~\ref{fig:noisy_middle}). At these values, GMSR is the next lowest model, and Q-Spec-Phase lies 0.0021--0.0063~rad below it in SAM and 6--11\% below it in RMSE (0.01465 against 0.01639 at $N_{\mathrm{XRF}} = 1$). Both margins widen as $N_{\mathrm{XRF}}$ falls.

The MLP, MST++, GMSR, and Q-Spec-Phase reach lower SAM and RMSE than the noisy measurement at every $N_{\mathrm{XRF}}$. The SAM of the U-Net stays between 0.4563 and 0.5053~rad at every $N_{\mathrm{XRF}}$. At $N_{\mathrm{XRF}} = 1$, the noisy measurement has 1.1253~rad SAM and 0.16844 RMSE, against 0.1524~rad and 0.01465 for Q-Spec-Phase. At $N_{\mathrm{XRF}} = 10^2$ and $10^3$, the SAM values of the four models lie within 0.0063 and 0.0018~rad of one another (0.1033--0.1096~rad at $10^2$). At $N_{\mathrm{XRF}} = 10^3$, the same $N_{\mathrm{XRF}}$ as the targets, the four models reach 0.0993--0.1011~rad SAM and 0.00554--0.00593 RMSE, against 0.1384~rad and 0.00753 for the noisy measurement, so their predictions carry less noise than the noisy measurement they read.

\subsection{Ablations}
\label{app:ablations}

\paragraph{Phase variants.} With fixed phases, the normalized state is proportional to \(\sqrt{1-x}-\sqrt{x}\) at each location. In the affine-phase variant, Eq.~\eqref{eq:phase} becomes
\[
  \phi^{(t+1)}
  =
  \phi^{(t)}
  +
  \mathcal{P}_t\!\left(
  \mathcal{D}_t(\phi^{(t)})
  \right).
\]

For Q-Spec-Phase and each ablation of Section~\ref{sec:ablations}, we take the per-sample standard deviation of each metric over the 400 test samples and average it over seeds. In the fixed-phase variant, the per-sample standard deviation of SAM rises from 0.0784 to 0.1556~rad. Relative to the affine-phase variant, Q-Spec-Phase lowers all three per-sample standard deviations (0.0784 against 0.0964~rad in SAM, 0.00545 against 0.00649 in RMSE, and 3.82 against 3.89~dB in PSNR). Q-Spec-Phase has a lower per-sample standard deviation in SAM than the linear readout variant (0.0784 against 0.0883~rad). The linear readout variant has lower per-sample standard deviations in RMSE (0.00518 against 0.00545) and PSNR (3.16 against 3.82~dB).

\subsection{Latent-Source Recovery}
\label{app:learned}

\paragraph{Component spectra and activations.} On the withheld channels, the spectrum of component \(\ell\) is \(s_c w_{c\ell}\), with the scale \(s_c\) from Eq.~\eqref{eq:calibration}. Its activation for a phantom is the mean of \(q_{p,\ell}\) over its sinogram locations. Its intensity fraction is the sum of \(s_c w_{c\ell}q_{p,\ell}\) over the withheld channels and test points, divided by the corresponding sum over all components.

\paragraph{Matching criteria.} We assign each peak to the nearest tabulated line within 0.05~keV, using the highest interior maximum when the global maximum lies at an end of the band. A component matches the line's element when the Spearman correlation between the component's activation and that element's presence across the 400 test phantoms is at least 0.5 and is the highest among the 20 elements. We retain the match with the largest intensity fraction for each element.

\paragraph{Seed 42.} The withheld interval of 3.76--11.24~keV contains K lines of Ti--Zn, L lines of W and Au, and Ca K$\beta$. The Ca K$\alpha$ line lies just below the interval. The ten components with the largest intensity fractions match these elements one to one (Table~\ref{tab:components}). Their peaks lie within 19~eV of the tabulated lines, below the 20~eV channel spacing. Together they account for 97.02\% of the scaled readout intensity, with Spearman correlations of 0.799--0.863.

\begin{table}[t]
  \caption{Element-matched components of the shared quadratic readout for seed 42. Values are from the main setting, and rows are ordered by intensity fraction. Tabulated energies are from xraylib~\citep{schoonjansXraylibLibraryXraymatter2011}. Correlation is the Spearman rank correlation between the activation of a component and the presence of its element across the 400 test samples.}
  \label{tab:components}
  \centering
  \small
  \setlength{\tabcolsep}{4pt}
  \begin{tabular}{llcccc}
    \toprule
    Element & Fluorescence line & Tabulated energy (keV) & Peak energy (keV) & Intensity fraction & Correlation \\
    \midrule
    Zn & K$\alpha$ & 8.639 & 8.620 & 0.1729 & 0.825 \\
    Ni & K$\alpha$ & 7.478 & 7.480 & 0.1711 & 0.863 \\
    Cu & K$\alpha$ & 8.048 & 8.040 & 0.1452 & 0.842 \\
    W & L$\alpha$ & 8.398 & 8.400 & 0.0962 & 0.821 \\
    Fe & K$\alpha$ & 6.404 & 6.400 & 0.0941 & 0.833 \\
    Mn & K$\alpha$ & 5.899 & 5.900 & 0.0825 & 0.799 \\
    Au & L$\alpha$ & 9.713 & 9.700 & 0.0769 & 0.842 \\
    Cr & K$\alpha$ & 5.415 & 5.420 & 0.0732 & 0.817 \\
    Ti & K$\alpha$ & 4.511 & 4.500 & 0.0460 & 0.811 \\
    Ca & K$\beta$ & 4.013 & 4.020 & 0.0120 & 0.831 \\
    \bottomrule
  \end{tabular}
\end{table}

\paragraph{Remaining components.} The other 22 components of seed 42 carry the remaining intensity fraction of 0.0298, at most 0.0067 each. Twenty of them peak at fluorescence lines of the same ten elements (five at Ca K$\beta$), and two peak farther than 0.05~keV from every tabulated fluorescence line. No component peaks at the Pb L$\alpha$ energy (10.55~keV), since the Pb L edges lie above the 12.1~keV beam energy and Pb therefore emits only M lines. The K lines of the light elements O to K fall below the block.

\paragraph{Seeds.} Across the five seeds, the correlations range from 0.792 to 0.863, and the matched components carry intensity fractions of 0.9565 to 0.9743 (Table~\ref{tab:components_seeds}).

\begin{table}[t]
  \caption{Elemental matches across five training seeds at the main X-ray setting. The intensity fraction is the share of scaled readout intensity in the withheld band carried by the matched components.}
  \label{tab:components_seeds}
  \centering
  \small
  \setlength{\tabcolsep}{4pt}
  \begin{tabular}{lccc}
    \toprule
    Seed & Matched elements & Spearman correlation & Intensity fraction \\
    \midrule
    42 & 10\,/\,10 & 0.799--0.863 & 0.9702 \\
    1337 & 10\,/\,10 & 0.799--0.863 & 0.9743 \\
    3407 & 10\,/\,10 & 0.792--0.863 & 0.9669 \\
    2333 & 10\,/\,10 & 0.793--0.863 & 0.9565 \\
    1024 & 10\,/\,10 & 0.796--0.863 & 0.9602 \\
    \bottomrule
  \end{tabular}
\end{table}

\end{document}